\documentclass[acmsmall,nonacm]{acmart}

\usepackage{booktabs}
\usepackage{array}
\usepackage{tikz}
\usetikzlibrary{shapes.geometric,arrows.meta,positioning,calc}

\newcolumntype{L}[1]{>{\raggedright\arraybackslash}p{#1}}
\newcommand{\Gi}{\ensuremath{\mathrm{G}_i}}

\begin{document}

\title[Assurance-Driven Decomposition of ML-Enabled Systems]{Assurance-Driven Decomposition of ML-Enabled Systems: A Collaborative Framework for Verifiable Intermediate Outputs in High-Stakes Human-in-the-Loop Domains}

\author{Dmitry Ryabtsev}
\affiliation{%
  \institution{HSE University}
  \city{Moscow}
  \country{Russia}}
\email{diryabtsev@edu.hse.ru}

\author{Boris Vasilyev}
\affiliation{%
  \institution{Utrecht University}
  \city{Utrecht}
  \country{Netherlands}}
\email{b.a.vasilyev@students.uu.nl}

\author{Sergey Shershakov}
\affiliation{%
  \institution{HSE University}
  \city{Moscow}
  \country{Russia}}
\email{sshershakov@hse.ru}

\renewcommand{\shortauthors}{Ryabtsev et al.}

\begin{abstract}
Machine-learning (ML) components are increasingly embedded in software systems whose outputs are reviewed by an accountable human expert (a clinician, an inspector, a controller) before any action is taken. An end-to-end model that maps raw input to a single conclusion gives that expert nothing to check except the conclusion itself, so the correctness of the system cannot be argued or verified at any finer grain than ``the model is usually right.'' This paper proposes an assurance-driven framework in which domain experts and software engineers jointly decompose an ML-enabled system so that each module produces an intermediate representation the expert can verify against an established domain reporting standard. The framework has two parts: four design principles (controlled scope, workflow structuring, narrow perception field, and intermediate representations), expressed as elements of a structured assurance argument, and a five-phase collaborative process covering requirements, architecture, module-level validation, integration, and monitoring. We instantiate the framework in a case study on ophthalmoscopic image analysis, in which fundus examination is decomposed into localization, segmentation, and classification modules aligned with the components of a clinical fundus report, and we give a goal-structured assurance argument for one module. An architectural analysis shows how the decomposition changes what a verifier can inspect and to what a failure can be attributed. A preliminary ablation on 216 expert-annotated images shows that restricting each module's input to the anatomical region named in its report component does not reduce task performance: optic-nerve-head shape classification accuracy rises from 56.7\% for a whole-image model to 80.1\% when the classifier receives only the localized region and its segmentation mask. We position the framework relative to assurance methods for ML, software engineering for ML, and requirements engineering for AI, and we describe the study of verification effort that the framework is designed to enable.
\end{abstract}

\begin{CCSXML}
<ccs2012>
   <concept>
       <concept_id>10011007.10011074.10011099</concept_id>
       <concept_desc>Software and its engineering~Software verification and validation</concept_desc>
       <concept_significance>500</concept_significance>
   </concept>
   <concept>
       <concept_id>10011007.10011006.10011008.10011024</concept_id>
       <concept_desc>Software and its engineering~Abstraction, modeling and modularity</concept_desc>
       <concept_significance>300</concept_significance>
   </concept>
   <concept>
       <concept_id>10011007.10011074.10011075.10011076</concept_id>
       <concept_desc>Software and its engineering~Requirements analysis</concept_desc>
       <concept_significance>300</concept_significance>
   </concept>
   <concept>
       <concept_id>10010147.10010257</concept_id>
       <concept_desc>Computing methodologies~Machine learning</concept_desc>
       <concept_significance>100</concept_significance>
   </concept>
</ccs2012>
\end{CCSXML}

\ccsdesc[500]{Software and its engineering~Software verification and validation}
\ccsdesc[300]{Software and its engineering~Abstraction, modeling and modularity}
\ccsdesc[300]{Software and its engineering~Requirements analysis}
\ccsdesc[100]{Computing methodologies~Machine learning}

\keywords{software engineering for machine learning, assurance cases, modular architectures, requirements engineering for AI, human-in-the-loop systems, verifiability, case study}

\maketitle

%% ===================================================================
\section{Introduction}
%% ===================================================================

Software systems that embed machine-learning (ML) components are now routinely proposed for settings where the system's output informs, but does not replace, a decision by an accountable human expert. Radiology and ophthalmology screening, industrial inspection, and safety monitoring are typical examples. In such a system the ML component is treated as a black box whose behaviour is specified only statistically, and the expert is expected to check the output before acting on it. The dominant architectural style for these components, however, is an end-to-end model that maps raw input directly to a final label, which gives the expert nothing to check except the label. The expert can agree or disagree with the conclusion. What the expert cannot do is inspect why the conclusion was reached, localize a fault to a stage of processing, or tell whether a correct conclusion was reached for the right reasons.

The problem here is verifiability, and the software engineering (SE) community has already described several of its causes: ML components are harder to modularize and to test in isolation than conventional software~\cite{amershi2019se4ml,sculley2015debt}, teams building ML-enabled systems struggle to agree on module boundaries and on whether components can be checked locally~\cite{nahar2022collaboration}, and requirements for ML components are hard to specify with domain stakeholders~\cite{ahmad2023re4ai,habiba2024re4ai}. The safety-assurance community, for its part, has developed structured methods for arguing about ML components, of which AMLAS~\cite{hawkins2021amlas} is the best known. Those methods were built for autonomous systems; they account for human oversight when scoping the argument, but the claim they ultimately support concerns the safety of the ML component's own behaviour. In a human-in-the-loop system the safety mechanism is the expert's verification step, and the engineering question is how to design the system so that this step is feasible.

This paper addresses that question. We argue that verifiability is an architectural property that should be designed in, and that the most direct way to do so is to decompose the ML-enabled system along the domain's own reporting standard, that is, the structured set of findings the expert is already trained to produce and check, so that each module emits an intermediate representation corresponding to one component of that report. Decomposition as such is an old idea in software engineering~\cite{parnas1972criteria}. What is new here is the use of the domain reporting standard as the decomposition criterion for an ML pipeline, and the use of the resulting intermediate representations as the evidence in a structured assurance argument that the system's outputs are verifiable.

We make the following contributions:
\begin{enumerate}
  \item A \textbf{framework} consisting of four design principles for verifiable ML-enabled systems (controlled scope, workflow structuring, narrow perception field, and intermediate representations), each expressed in the vocabulary of structured assurance arguments, and a five-phase collaborative process in which domain experts and engineers act as co-architects (Section~\ref{sec:framework}).
  \item A \textbf{case study} instantiating the framework for ophthalmoscopic image analysis, including a goal-structured assurance argument for the optic-nerve-head (ONH) segmentation module (Section~\ref{sec:casestudy}).
  \item A \textbf{preliminary evaluation} of whether the decomposition changes what a verifier can inspect and what a failure can be attributed to (analysed architecturally), and whether restricting each module's input to its report component costs task performance (measured by an ablation on 216 expert-annotated fundus images) (Section~\ref{sec:evaluation}).
\end{enumerate}

The status of the evidence should be stated plainly. The framework is a design method. The case study is a single instantiation, currently between the integration and deployment phases. The quantitative result is an ablation over architectural variants and is not a measurement of verification effort by human experts; we report it because it answers the most common objection to decomposition, namely that narrowing a module's input must hurt accuracy. Direct measurement of verification effort is the study the framework is designed to make possible, and Section~\ref{sec:discussion} describes it.

%% ===================================================================
\section{Background and Related Work}
\label{sec:background}
%% ===================================================================

\subsection{Assurance Cases for ML Components}

An assurance case is a structured argument, supported by evidence, that a system satisfies some property of interest in a given context~\cite{kelly2004gsn}. Goal Structuring Notation (GSN) is the most widely used graphical notation for such arguments. Its elements are goals (claims to be supported), strategies (how a goal is decomposed into sub-goals), solutions (evidence items that terminate a branch), and context, assumption, and justification nodes that scope and defend the argument. An argument pattern is a reusable GSN structure with parameters to be instantiated for a particular system~\cite{ward2020interpretability}. We use this vocabulary throughout.

A growing body of SE research adapts assurance cases to ML components. AMLAS~\cite{hawkins2021amlas} is a six-stage process (scoping, requirements, data management, model learning, model verification, deployment) for constructing the ML-component part of a system safety case; each stage produces artefacts and an argument fragment linked to system-level safety requirements. Dong et al.~\cite{dong2023reliability} extend it with a quantitative decomposition of system-level reliability targets into component-level requirements. Ward and Habli~\cite{ward2020interpretability} give a GSN pattern for arguing that an ML component is sufficiently interpretable in its intended context. Ashmore et al.~\cite{ashmore2021assuring} survey assurance desiderata across the ML lifecycle, and Davidson et al.~\cite{davidson2025assuring} walk through AMLAS for an autonomous-vehicle use case.

AMLAS and its extension are the closest methodological relatives of the process we propose, and Table~\ref{tab:phases} aligns the two. AMLAS acknowledges human oversight as part of the operating context, but its argument is about the ML component's behaviour. The differences are (i)~our top-level claim is verifiability of the component's outputs by a human expert, not safety of an autonomous function, (ii)~our decomposition criterion is given externally by a domain standard instead of being derived from hazard analysis, and (iii)~domain experts participate as co-architects in every phase, whereas AMLAS treats domain expertise mainly as an input to requirements and data specification. Where a system's outputs are acted on autonomously, AMLAS applies directly and our framework is at most a complement. Ward and Habli's interpretability pattern is complementary in a different way: our narrow-perception-field principle (Section~\ref{sec:principles}) is one concrete way of discharging that pattern's leaf obligations, because a module that consumes only a named anatomical region has an interpretation fixed by construction.

\subsection{Software Engineering for ML and Requirements Engineering for AI}

Amershi et al.~\cite{amershi2019se4ml} describe a nine-stage ML workflow observed in industrial practice and identify, among the ways ML changes software engineering, that ML components are harder to modularize than software components, because models are entangled with their training data and because boundaries between models are not enforced by interfaces in the conventional sense. Sculley et al.~\cite{sculley2015debt} describe the same phenomenon as technical debt, under the headings of entanglement, undeclared consumers, and boundary erosion. Nahar et al.~\cite{nahar2022collaboration} report an interview study of collaboration in ML-enabled system development and single out ``system decomposition, local checking and system evaluation'' as a recurring source of friction: teams disagree about where model boundaries should fall and about whether a component can be validated locally or only through end-to-end evaluation. This literature is descriptive; it reports how practitioners work and where they struggle.

Requirements engineering for AI (RE4AI) has become a named subfield. Two systematic mapping studies~\cite{ahmad2023re4ai,habiba2024re4ai} find that existing work concentrates on elicitation and analysis, that specification and validation of requirements for ML components remain the least mature activities, and that explainability requirements and the gap between ML engineers and domain stakeholders are the most prevalent challenges. Vogelsang and Borg~\cite{vogelsang2019re4ml} report that data scientists rarely receive requirements in a form they can act on and negotiate them informally with domain experts.

Our framework gives a prescriptive answer to one instance of these problems, specialized to settings where the system's consumer is a domain expert and a reporting standard exists. It specifies where module boundaries fall (at the components of the standard), what each module's requirement is (to produce a report component the expert can verify), and how domain experts participate (as co-architects, not only as sources of labels).

\subsection{Architecture Patterns and ML Testing}

Eriksson et al.~\cite{eriksson2026patterns} extract fourteen design patterns from 49 component models of ML-enabled systems and validate them through expert interviews; several concern the placement and isolation of ML components within a larger system. Our pipeline is an instance of such decomposition. We do not claim a new pattern; our contribution is a criterion for choosing the decomposition and an argument for why that criterion yields verifiability.

Zhang et al.~\cite{zhang2022mltesting} survey ML testing and observe that component-level testing is less explored than end-to-end testing and that test oracles are a central difficulty. Intermediate representations in the vocabulary of a reporting standard supply oracles, since experts already produce ground truth for each report component in the course of their normal work. The framework therefore shifts part of the testing problem from ``is the final label right?'' to smaller questions that domain experts can answer without ML expertise.

\subsection{Domain Motivation: Clinical AI Adoption}

The medical-AI literature documents a persistent gap between reported model performance and clinical uptake~\cite{kelly2019challenges,topol2019highperformance}. Nagendran et al.~\cite{nagendran2020ai} found that studies comparing deep-learning algorithms to clinicians frequently have design and reporting weaknesses, and Wynants et al.~\cite{wynants2020covid} found nearly all published COVID-19 prediction models to be at high risk of bias. Beede et al.~\cite{beede2020human} showed, in a field deployment of a diabetic-retinopathy system, that workflow fit rather than accuracy determined usability. Studies of clinician attitudes report that the ability to verify an output against one's own reasoning is a precondition for trust~\cite{asan2020trust,cai2019helloai,tonekaboni2019clinicians}, and Cabitza et al.~\cite{cabitza2017unintended} warn of deskilling and over-reliance as unintended consequences of ML decision support. Model Facts labels~\cite{sendak2020modelfacts} address transparency about a model's provenance and validation but not verifiability of individual outputs. On the modelling side, Sayres et al.~\cite{sayres2019integrated} found that graders assisted by attribution heatmaps behaved differently from graders shown only a grade, Papadopoulos et al.~\cite{papadopoulos2021interpretable} obtain interpretable diabetic-retinopathy detection by classifying image patches and aggregating with attention, and Tanida et al.~\cite{tanida2023regionguided} generate radiology reports region by region so that each sentence can be traced to an anatomical location. These works motivate our case study, but they evaluate model behaviour, not the engineering process or the architecture.

%% ===================================================================
\section{A Framework for Assurance-Driven Decomposition}
\label{sec:framework}
%% ===================================================================

\subsection{Setting and Top-Level Claim}

The framework applies to ML-enabled systems with the following characteristics. The system consumes domain data (images, signals, records) and produces a \emph{structured status report}, meaning a set of findings about the input, each drawn from a finite vocabulary fixed by a domain reporting standard. The report is consumed by an accountable domain expert who decides whether to act on it. The expert is trained to produce such reports unaided and can therefore judge whether a given report component is correct for a given input. We call the expert the \emph{verifier}.

The top-level claim of the assurance argument is:
\begin{quote}
\textbf{G0.} \emph{Each component of the status report produced by the system for a given input can be verified by the verifier, against the domain reporting standard, with effort bounded by the effort of verifying that component in an unaided report.}
\end{quote}

The claim does not say that the system is accurate or that it is safe in isolation. It says that the system's outputs are checkable at the granularity the domain already uses, and are no harder to check than the expert's own work. In a human-in-the-loop system this is the property on which the safety of the overall socio-technical system rests, because the expert's verification step is the safety mechanism. Accuracy remains important, since a system that is checkable but usually wrong is useless, but it enters the argument as a supporting claim about the value of the system and not as the claim that establishes trustworthiness. The framework does not claim that decomposition improves accuracy; it claims that decomposition along the reporting standard yields verifiability, and that the accuracy cost of doing so must be measured.

\begin{table}[t]
\caption{The four design principles and their role in the assurance argument for G0.}
\label{tab:principles}
\small
\begin{tabular}{@{}L{0.18\linewidth}L{0.27\linewidth}L{0.48\linewidth}@{}}
\toprule
\textbf{Principle} & \textbf{GSN role} & \textbf{What it contributes to the argument} \\
\midrule
Controlled scope & Context (C) and Assumption (A) & Fixes the report components the system claims to produce and the operating conditions under which G0 is claimed; excludes everything else. \\
\addlinespace
Workflow structuring & Strategy (S) & Decomposes G0 into one sub-goal per report component, following the structure of the expert's own reporting workflow. \\
\addlinespace
Narrow perception field & Sub-goal (\Gi) and Justification (J) & For each component, the module that produces it consumes only the input region that the standard associates with that component; this justifies that the module's output has a fixed clinical interpretation. \\
\addlinespace
Intermediate representations & Solution (Sn) & Each module emits an inspectable artefact (a location, a mask, a categorical label) in the vocabulary of the standard; these artefacts are the evidence that terminates each branch. \\
\bottomrule
\end{tabular}
\end{table}

\subsection{Four Design Principles as Argument Elements}
\label{sec:principles}

Table~\ref{tab:principles} maps the four principles to elements of the argument for G0.

\paragraph{Controlled scope.}
The system's claims are bounded by the reporting standard and by explicitly stated operating conditions, and not by what the model happens to be able to learn. The collaborators enumerate the report components the system will produce, the input conditions under which it will produce them (image quality, acquisition protocol), and the components it will not attempt. In GSN terms these become context and assumption nodes attached to G0. Unbounded or implicit scope is a documented source of failed deployments and unverifiable requirements~\cite{habiba2024re4ai,kelly2019challenges}.

\paragraph{Workflow structuring.}
G0 is decomposed by the strategy ``argue over each report component separately, in the order in which the expert's workflow produces them,'' yielding one sub-goal \Gi{} per component. The decomposition follows the expert's reasoning and not the data flow that would be most convenient for a model, and this is what makes the sub-goals meaningful to the verifier. Clinicians report that they need to understand how a system arrives at its outputs before relying on them~\cite{cai2019helloai,tonekaboni2019clinicians}. Parnas~\cite{parnas1972criteria} warned against decomposing a system by its processing steps, and the modules here do follow the steps of the expert's workflow. What makes the decomposition defensible on his criterion is that each module boundary coincides with a report component defined by the standard, so the interface between modules is stable and owned by the domain, and the design decision hidden behind it, namely how that component is computed (the model, its training data, its preprocessing), can change without affecting the other modules.

\begin{table}[t]
\caption{The five phases, their deliverables, and their correspondence to AMLAS stages and the industrial ML workflow of Amershi et al.}
\label{tab:phases}
\small
\begin{tabular}{@{}L{0.22\linewidth}L{0.27\linewidth}L{0.205\linewidth}L{0.205\linewidth}@{}}
\toprule
\textbf{Phase} & \textbf{Deliverable} & \textbf{AMLAS stage(s)} & \textbf{Amershi et al.\ stage(s)} \\
\midrule
1. Workflow analysis and requirements specification & Report-component inventory; per-component acceptance criteria; scope statement (C/A nodes) & Scoping; ML safety requirements & Requirements \\
\addlinespace
2. Modular architecture design & Module--component map; interface contracts; intermediate-representation formats (S and \Gi{} nodes) & (Implicit in requirements) & Requirements; model design \\
\addlinespace
3. Progressive module development with domain validation & Per-module models; per-module evidence against acceptance criteria (Sn nodes) & Data management; model learning; model verification & Data collection/\allowbreak cleaning/\allowbreak labelling; feature eng.; training; evaluation \\
\addlinespace
4. Integration and workflow validation & Integrated pipeline; verifier-facing interface; end-to-end evidence & Model deployment & Deployment \\
\addlinespace
5. Deployment and continuous refinement & Verification and override logs; refinement backlog & (Runtime monitoring, out of AMLAS scope) & Monitoring \\
\bottomrule
\end{tabular}
\end{table}

\paragraph{Narrow perception field.}
Each module consumes only the input region that the standard associates with its report component. A module that assesses ONH shape sees the localized ONH and its boundary, and nothing else of the retina. Most of the assurance value of the framework comes from this principle, for three reasons. It fixes the interpretation of the module's output by construction, because the output is a statement about that region and cannot silently depend on features elsewhere in the input. It makes a wrong output attributable, because if the region was correctly delimited the fault is in the assessment, and otherwise the fault is upstream. And it makes the module's requirement stateable in domain terms (``given a correctly delimited ONH, classify its shape per the standard''), which is what RE4AI finds difficult for end-to-end models. In the argument the principle appears as a justification node attached to each \Gi.

\paragraph{Intermediate representations.}
Each module emits an artefact in the vocabulary of the standard (a bounding region, a segmentation boundary, a categorical grade) that the verifier can inspect directly. These artefacts are the solution nodes of the argument: the evidence that \Gi{} has been met for a given input is that the corresponding artefact is present, well formed, and correct on inspection. Because experts already produce and check these artefacts unaided, no new verification skill is required and an oracle for each artefact type already exists (Section~\ref{sec:background}).

\subsection{Five-Phase Collaborative Process}

The principles are realized through a process in which domain experts and engineers act as co-architects. Table~\ref{tab:phases} lists the phases and their deliverables and aligns them with AMLAS~\cite{hawkins2021amlas} and with the industrial workflow of Amershi et al.~\cite{amershi2019se4ml}.

\paragraph{Phase 1: Workflow analysis and requirements specification.}
The collaborators jointly analyse how the status report is produced and used in current practice, including which components it contains, in what order they are assessed, which are rate-limiting, and what the standard says about each. The deliverable lists each report component the system will produce, an acceptance criterion for it in domain terms, and the scope statement. The phase ends when both parties agree the inventory is complete and each criterion is one the expert could apply to an unaided report. Because the specification is written in the domain's vocabulary, the ML engineer's task is to propose a module that meets it.

\paragraph{Phase 2: Modular architecture design.}
Engineers propose an architecture that maps each report component to one module, and the collaborators negotiate module boundaries, interface contracts, and the format of each intermediate representation. Typical module roles are input-quality assessment, structure extraction (localization and segmentation), interpretative assessment (classification and measurement), and report assembly. The boundary negotiation that Nahar et al.~\cite{nahar2022collaboration} describe as contested becomes manageable because the standard supplies candidate boundaries and the Phase-1 criteria supply the local checks. The phase ends when the experts confirm that the architecture will produce every component in the inventory and that each intermediate representation is one they can inspect.

\paragraph{Phase 3: Progressive module development with domain validation.}
Modules are developed and validated one at a time against their Phase-1 criteria. A segmentation module, for instance, is judged on whether its boundaries support the downstream measurements the standard requires, and not on a generic overlap metric alone. Experts review intermediate representations directly and either accept the module or feed back a revised criterion. Traceability from each module to its report component is maintained.

\paragraph{Phase 4: Integration and workflow validation.}
Accepted modules are integrated, and the focus shifts to the verifier-facing interface: how intermediate representations are presented so that each report component can be checked quickly, and how the system behaves when an upstream module fails. A localization miss should be reported as ``ONH not found'' and must not turn into a confident downstream grade. The phase ends when experts confirm, under realistic conditions, that they can verify complete reports and that failures are attributable.

\paragraph{Phase 5: Deployment and continuous refinement.}
The system is deployed and instrumented to record which report components verifiers accept, correct, or override. Periodic joint reviews re-open earlier phases when the logs indicate that a criterion, a boundary, or a representation is inadequate.

%% ===================================================================
\section{Case Study: Ophthalmoscopic Status Reports}
\label{sec:casestudy}
%% ===================================================================

We instantiated the framework in an ongoing collaboration between practising ophthalmologists and our software-engineering research group. The case follows the structure recommended for exploratory SE case studies~\cite{runeson2009guidelines}; threats to validity are discussed in Section~\ref{sec:threats}.

\subsection{Context and Status}

Fundus (retinal) photography is a standard point-of-care examination. The examining clinician produces a structured report whose components include the location and appearance of the optic nerve head (ONH), the macula, and the retinal vasculature, with categorical assessments of ONH shape, size, and cup-to-disc characteristics defined by the profession's reporting conventions. This report is the object the framework decomposes.

The collaboration is currently in Phase~4. The localization and segmentation modules are trained and their intermediate representations are implemented, classification modules for the ONH components are trained, and classification modules for the remaining components are in progress.

\begin{figure}[t]
  \centering
  \includegraphics[width=\linewidth]{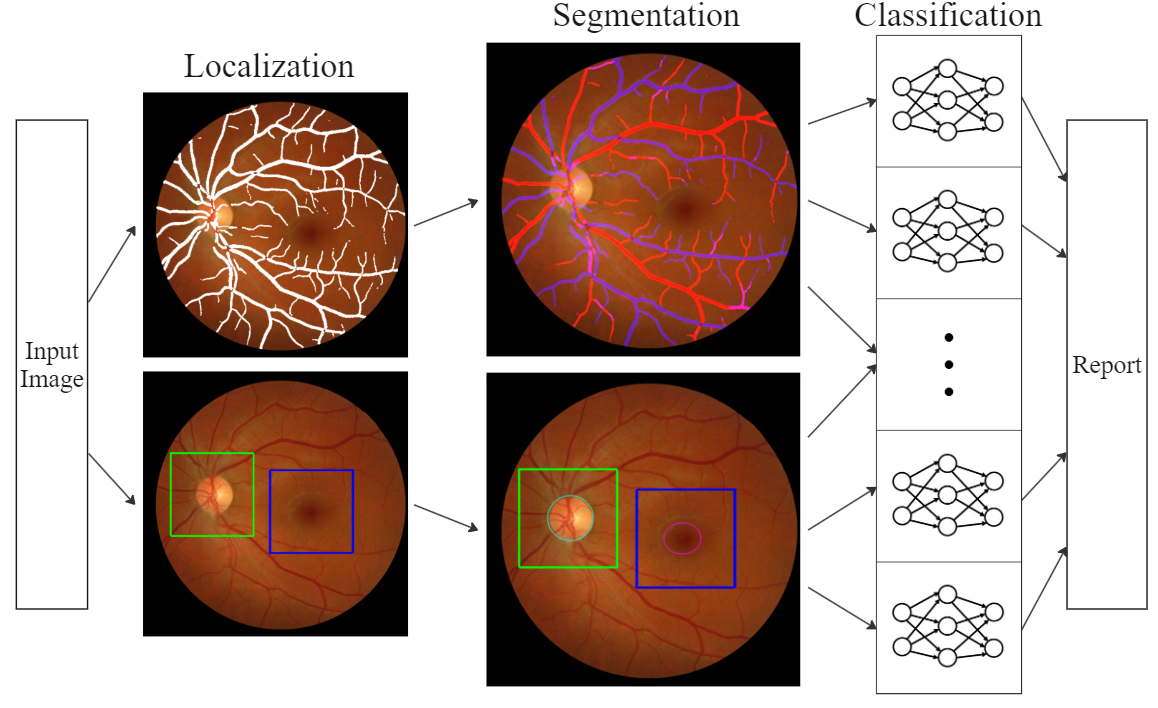}
  \caption{Modular pipeline for fundus status-report generation. Each module emits an intermediate representation in the vocabulary of the clinical report.}
  \Description{A left-to-right pipeline. An input fundus image feeds a localization stage, shown as a vessel map and a fundus photograph with bounding boxes around the optic nerve head and the macula. These feed a segmentation stage, shown as a colour-coded vessel segmentation and the same photograph with outlines drawn around the optic nerve head and macula inside their boxes. Arrows lead from the segmentation outputs to a column of classification networks, whose outputs converge on a final report.}
  \label{fig:pipeline}
\end{figure}

\subsection{Requirements and Architecture (Phases 1 and 2)}

Phase~1 produced an inventory of report components and, for each, an acceptance criterion in clinical terms (for example, ``the ONH boundary is placed where the clinician would place it for the purpose of assessing disc size''). The scope statement restricts the system to colour fundus photographs of acceptable quality and to the enumerated components; it explicitly excludes diagnosis.

Phase~2 produced the three-stage architecture in Figure~\ref{fig:pipeline}. A localization module finds the ONH and macula using conventional computer-vision techniques (preprocessing, edge detection, template matching~\cite{bradski2000opencv}) and emits bounding regions. A segmentation module applies Attention U-Net models~\cite{oktay2018attention} to the localized regions to emit boundary masks for the ONH and macula. The ONH model was trained on clinically validated subsets of the RIGA dataset~\cite{almazroa2018riga}, which provides optic-disc and cup annotations; the macula model was trained on annotations produced by the collaborating ophthalmologists.
Vessel segmentation follows Budai et al.~\cite{budai2013vessel}. A classification module consumes each localized region together with its mask and emits the categorical assessments the report requires, using transfer learning from standard backbones~\cite{he2016resnet,huang2017densenet}. The output of each stage is an intermediate representation in the report's vocabulary (a location, a boundary, or a grade). The choice of a conventional localization stage was made for assurance reasons: its failures are deterministic and inspectable, and a failure to find the ONH is reported as such.

\subsection{Assurance Argument for the ONH Segmentation Module}

\begin{figure}[t]
\centering
\begin{tikzpicture}[
    font=\scriptsize,
    node distance=6mm and 7mm,
    every node/.style={align=center, line width=0.5pt},
    goal/.style={draw, rectangle, text width=3.5cm, inner sep=3pt},
    subgoal/.style={draw, rectangle, text width=3.1cm, inner sep=3pt, minimum height=1.25cm},
    context/.style={draw, rectangle, rounded corners=8pt, text width=2.6cm, inner sep=3pt},
    strategy/.style={draw, trapezium, trapezium left angle=72, trapezium right angle=108,
                     trapezium stretches body, text width=3.3cm, inner xsep=2pt, inner ysep=3pt},
    justification/.style={draw, ellipse, text width=2.6cm, inner sep=0.5pt},
    solution/.style={draw, circle, text width=1.7cm, inner sep=0.5pt, minimum size=2.2cm},
    supported/.style={-{Latex[length=2mm]}, line width=0.5pt},
    incontext/.style={-{Triangle[open,length=2mm,width=2mm]}, line width=0.5pt},
  ]
  % Top level: goal with its two context nodes
  \node[goal] (G1)
    {\textbf{G1} The ONH boundary reported for a given image can be verified by the clinician with effort bounded by that of placing the boundary unaided.};
  \node[context, left=9mm of G1] (C2)
    {\textbf{C2} ``ONH boundary'' as defined in the clinical reporting standard.};
  \node[context, right=9mm of G1] (C1)
    {\textbf{C1} Colour fundus photograph of acceptable quality; ONH within field of view (Phase-1 scope statement).};

  % Strategy and its justification
  \node[strategy, below=7mm of G1] (S1)
    {\textbf{S1} Argue that the boundary is produced from an interpretable input, is emitted in an inspectable form, and meets the Phase-1 acceptance criterion.};
  \node[justification, anchor=west] (J1) at (S1.east -| C1.west)
    {\textbf{J1} Narrow perception field: the module consumes only the localized ONH region, so its output is a statement about that region by construction.};

  % Sub-goals: one row with aligned tops, below whichever of S1/J1 is lower
  \coordinate (row) at ($(S1.south |- J1.south) + (0,-6mm)$);
  \node[subgoal, anchor=north] (G12) at (row)
    {\textbf{G1.2} The module emits a boundary mask overlaid on the region, in the form clinicians use to mark discs.};
  \node[subgoal, left=5mm of G12] (G11)
    {\textbf{G1.1} The module's input is the localized ONH region emitted by the localization module, or an explicit ``not found.''};
  \node[subgoal, right=5mm of G12] (G13)
    {\textbf{G1.3} On the validation set, the mask satisfies the clinician-defined acceptance criterion for size assessment.};

  % Solutions
  \node[solution, below=6mm of G11] (Sn1)
    {\textbf{Sn1} Interface contract; localization-failure test cases};
  \node[solution, below=6mm of G12] (Sn2)
    {\textbf{Sn2} Rendered mask overlays reviewed in Phase~3};
  \node[solution, below=6mm of G13] (Sn3)
    {\textbf{Sn3} Phase-3 clinical review record on validation set};

  % Edges
  \draw[incontext] (G1) -- (C2);
  \draw[incontext] (G1) -- (C1);
  \draw[supported] (G1) -- (S1);
  \draw[incontext] (S1) -- (J1);
  \draw[supported] (S1.south) -- (G11.north);
  \draw[supported] (S1.south) -- (G12.north);
  \draw[supported] (S1.south) -- (G13.north);
  \draw[supported] (G11) -- (Sn1);
  \draw[supported] (G12) -- (Sn2);
  \draw[supported] (G13) -- (Sn3);
\end{tikzpicture}
\caption{GSN argument fragment for the ONH-boundary report component. Rectangles are goals, the trapezium is a strategy, rounded rectangles are context, the ellipse is a justification, and circles are solutions (evidence). The four principles appear as C1/C2 (controlled scope), S1 (workflow structuring), J1 (narrow perception field), and Sn1--Sn3 (intermediate representations).}
\Description{A goal structure. Goal G1, that the reported ONH boundary can be verified by the clinician with effort bounded by placing it unaided, is in the context of C2 (the standard's definition of ONH boundary) and C1 (the Phase-1 scope statement). G1 is supported by strategy S1, which has justification J1 (narrow perception field). S1 decomposes into sub-goals G1.1 (the input is the localized region or an explicit not-found), G1.2 (the module emits an inspectable boundary overlay), and G1.3 (the mask meets the clinical acceptance criterion on the validation set). These are supported by solutions Sn1 (interface contract and localization-failure tests), Sn2 (rendered overlays reviewed in Phase 3), and Sn3 (the Phase-3 clinical review record).}
\label{fig:gsn}
\end{figure}
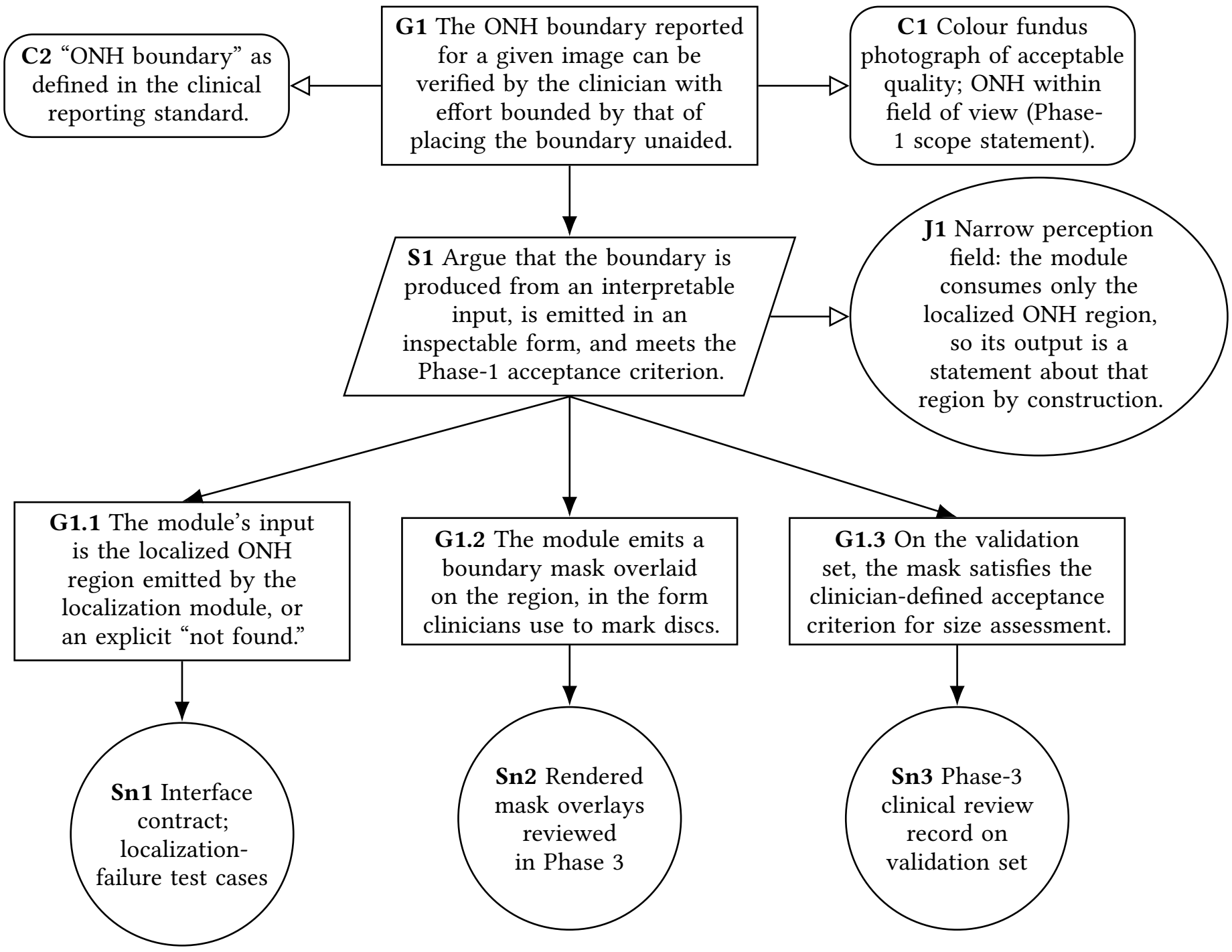

Figure~\ref{fig:gsn} shows the GSN fragment for the sub-goal corresponding to the ONH boundary component. It is one branch of the argument for G0; the branches for the other components have the same shape with different context, module, and evidence.

Two features of the argument should be noted. G1.1 makes the interface contract between modules part of the evidence: the segmentation module's claim is conditional on receiving a correctly localized region, and the failure mode of the localization module is an explicit output, not a silent degradation. And the oracle for Sn3 is a clinical review record, not a generic overlap score; clinicians reviewed masks against the Phase-1 question of whether the boundary supports the size assessment they would make. This is what allows the branch to end in evidence a verifier can understand.

%% ===================================================================
\section{Evaluation}
\label{sec:evaluation}
%% ===================================================================

We evaluate the framework against two questions that follow from G0.
\begin{itemize}
  \item \textbf{RQ1.} Does decomposition along the reporting standard change what the verifier can inspect and what a failure can be attributed to, relative to an end-to-end model?
  \item \textbf{RQ2.} Does restricting each module's input to the region named by its report component cost task performance?
\end{itemize}
RQ1 is answered by architectural analysis of the case-study system, RQ2 by a controlled ablation.

\subsection{RQ1: Inspectability and Fault Attribution}

Table~\ref{tab:inspect} compares the end-to-end and modular configurations for the ONH shape component along the dimensions that follow from the argument in Figure~\ref{fig:gsn}.

The comparison is analytical, not empirical. Two rows carry the weight. A disagreement with the end-to-end model's single artefact says nothing about the cause, whereas a disagreement at the modular system's final grade can be localized to one of three modules by inspecting the two upstream artefacts. And on an input outside the scope statement, the modular system refuses explicitly, whereas the end-to-end model returns a grade that looks like any other. For RQ1 we conclude that the decomposition changes inspectability and attribution in the way G0 requires, and that this follows from the architecture and not from any property of the trained models.

\begin{table}[t]
\caption{What a verifier can inspect, and to what a wrong ONH-shape grade can be attributed, under the two configurations.}
\label{tab:inspect}
\small
\begin{tabular}{@{}L{0.22\linewidth}L{0.33\linewidth}L{0.38\linewidth}@{}}
\toprule
 & \textbf{End-to-end (whole image)} & \textbf{Modular (localized ONH + mask)} \\
\midrule
Artefacts available to the verifier & Final grade only & ONH location; ONH boundary mask; final grade \\
\addlinespace
Oracle available for each artefact & Expert grade of the whole image & Expert judgement of location; expert boundary marking (as in RIGA); expert grade \\
\addlinespace
Attribution of a wrong grade & Cannot be attributed more finely than ``the model erred'' & Localization miss (location wrong); boundary error (mask wrong given location); assessment error (grade wrong given correct mask) \\
\addlinespace
Behaviour on out-of-scope input (e.g., ONH outside field of view) & Emits a grade & Localization emits ``not found''; downstream modules do not run \\
\addlinespace
Requirement stateable in domain terms & ``Grade the image'' & ``Given a correctly delimited ONH, grade its shape per the standard'' \\
\bottomrule
\end{tabular}
\end{table}

\begin{table}[t]
\caption{Mean five-fold cross-validated accuracy (\%) for ONH report components under three architectural variants ($n = 216$).}
\label{tab:ablation}
\begin{tabular}{@{}lccc@{}}
\toprule
\textbf{Report component} & \textbf{Whole image} & \textbf{Localized ONH} & \textbf{Localized ONH + mask} \\
\midrule
ONH shape & 56.7 & 68.3 & 80.1 \\
ONH size  & 58.1 & 70.8 & 83.3 \\
\bottomrule
\end{tabular}
\end{table}

\subsection{RQ2: Performance Cost of the Narrow Perception Field}
\label{sec:rq2}

During Phase~3 the collaboration had to answer the usual objection to decomposition: that a module which sees only a small region of the image must perform worse than one that sees everything. We tested this for the ONH shape and size components. The dataset comprised 216 colour fundus images with expert annotations of ONH shape and ONH size, each a categorical grade per the reporting standard. Three architectural variants were compared: a classifier receiving the full fundus image (the end-to-end baseline); a classifier receiving only the ONH region emitted by the localization module; and a classifier receiving the ONH region and the segmentation mask as a fourth input channel (the framework's configuration). All variants used a ResNet-50 backbone~\cite{he2016resnet}; the third was adapted to four-channel input. Training used five-fold stratified cross-validation with learning rate $10^{-4}$ and batch size~4. Table~\ref{tab:ablation} reports mean accuracy across folds.

The ablation shows no performance cost. Each narrowing of the perception field improves accuracy for both components, and the framework configuration improves ONH shape accuracy from 56.7\% to 80.1\% and ONH size accuracy from 58.1\% to 83.3\% relative to the whole-image baseline. We interpret this cautiously: the dataset is small, the two components are closely related, and no confidence intervals or significance tests are reported. One likely explanation is that with 216 images a whole-image classifier has too little data to learn where to look, whereas the localization and segmentation modules bring that knowledge from other sources~\cite{almazroa2018riga,budai2013vessel}; if so, the effect would shrink with more data. The structure of the result matters more than its magnitude for the framework. The variants differ in one architectural decision at a time, so the ablation attributes the improvement to each module separately, which is the kind of module-level evidence that the intermediate-representation principle is meant to make available and that an end-to-end model cannot provide about its own performance. For RQ2 we conclude that, for these components, the narrow perception field did not cost accuracy.

\subsection{Threats to Validity}
\label{sec:threats}

\paragraph{Construct validity.}
G0 is stated in terms of verifier effort, but RQ1 measures inspectability and attributability, which are necessary but not sufficient for bounded effort. A system could expose three inspectable artefacts that are each harder to check than the final grade. We consider this unlikely when the artefacts are ones the expert already produces, but it has to be measured (Section~\ref{sec:discussion}). RQ2 uses accuracy; for some report components, agreement with a panel would be more appropriate.

\paragraph{Internal validity.}
The ablation controls the architectural variable, but hyperparameters were not tuned separately per variant, and the baselines may be under-optimized. The small dataset makes fold-to-fold variance a concern we cannot currently quantify.

\paragraph{External validity.}
The case study is a single system in a single domain, at Phase~4 and not yet deployed. Ophthalmoscopy is a favourable domain, because the reporting standard is well established and anatomical regions are spatially separable. Domains with weaker standards, or with report components that depend on global context, will be harder, and the framework's applicability there is untested.

\paragraph{Reliability.}
The Phase-1 and Phase-2 deliverables were produced by one collaboration and cannot be reproduced from this paper alone. The code for the ablation is available as described in the Data Availability section, but the images themselves cannot be shared.

%% ===================================================================
\section{Discussion}
\label{sec:discussion}
%% ===================================================================

\paragraph{Contribution to SE4ML\@.}
The descriptive SE4ML literature has established that module boundaries in ML-enabled systems are contested and that local checking is hard. The framework contributes a decomposition criterion that is external to the ML team, and therefore not renegotiated as models change, together with a mechanism that makes local checking possible without ML expertise. It should be read as a specialization of AMLAS-style assurance to human-in-the-loop systems, where the top-level claim changes from ``the ML component is acceptably safe'' to ``the ML component's outputs are verifiable by the accountable expert.''

\paragraph{Limitations.}
The framework presupposes a reporting standard and an expert consumer. These hold in much of medical imaging, non-destructive testing, and safety inspection. Where a standard is absent, Phase~1 must first construct one, which is a requirements-engineering task in its own right. Where the consumer is not an expert, the intermediate representations lose their oracles and a different argument is needed. And where the system's outputs are acted on autonomously, the verifiability claim is the wrong top-level claim and AMLAS applies directly.

\paragraph{The evidence gap, and how to close it.}
The most important limitation of this paper is that G0 is a claim about verification effort and we have not measured verification effort. The framework makes such a measurement easy to design. Clinicians would be shown the same set of images under the end-to-end and modular configurations, with a known proportion of module-level faults seeded, and the time to accept or reject each report component and the accuracy of fault localization would be recorded. Phase-5 instrumentation (acceptance, correction, and override logs) yields the same measures in deployment. A second kind of evidence concerns the process itself: requirements churn across phases, the number of module-acceptance iterations, and the friction points at module boundaries, which would allow comparison with the challenges Nahar et al.~\cite{nahar2022collaboration} report for unstructured collaboration. Both studies are planned; this paper establishes the framework and the case-study system on which they will be run.

%% ===================================================================
\section{Conclusion}
%% ===================================================================

We have proposed a framework for engineering ML-enabled systems whose outputs are reviewed by accountable domain experts. It decomposes the system along the domain's own reporting standard so that each module emits an intermediate representation the expert can verify, and organizes the design as a structured assurance argument whose top-level claim is verifiability. An ophthalmoscopy case study shows that the decomposition converts a single agree/disagree check into per-component checks against oracles clinicians already produce, and that restricting each module's input to its report component did not cost accuracy on the two components tested. The direct measurement of verification effort is the next study, and this paper provides the framework and the system on which it will be run.

\section*{Data Availability}

The training and evaluation code for the three architectural variants of Section~\ref{sec:rq2}, the fold assignments, the trained localization and segmentation models, the Phase-1 report-component inventory and acceptance criteria, and the GSN argument in machine-readable form are available from the authors on request. The 216 annotated fundus images used in the ablation and their expert annotations cannot be shared because the dataset contains personally identifiable information (PII).

%% ===================================================================
%% References (embedded so that arXiv does not need to run BibTeX)
%% ===================================================================

\end{document}